\documentclass[english]{lni}

\usepackage[bookmarks=false]{hyperref}

\usepackage{booktabs}
\usepackage{array}
\usepackage{xcolor}
\usepackage{tikz}
\usetikzlibrary{positioning,arrows.meta}

\makeatletter
\newcommand{\fact}[1]{\ifcsname fact@#1\endcsname\csname fact@#1\endcsname\else\errmessage{undefined fact: #1}\textbf{??}\fi}
\newcommand{\deffact}[2]{\expandafter\gdef\csname fact@#1\endcsname{#2}}
\makeatother
\deffact{a.runs}{30}
\deffact{agr.earlier.dice}{0.71}
\deffact{agr.earlier.same}{93}
\deffact{agr.final.dice}{0.92}
\deffact{agr.final.same}{93}
\deffact{agr.final.same.max}{98}
\deffact{agr.final.same.min}{87}
\deffact{agr.kappa.max}{0.93}
\deffact{agr.kappa.min}{0.79}
\deffact{b.runs}{18}
\deffact{b.times}{three times}
\deffact{cfg.d.bool}{5}
\deffact{cfg.d.emb}{2}
\deffact{cfg.d.rules}{13}
\deffact{cfg.d.vote}{8}
\deffact{cfg.d.wsr}{8}
\deffact{cfg.g.emb}{13}
\deffact{cfg.g.ens}{2}
\deffact{cfg.g.ml}{11}
\deffact{cfg.g.sup}{13}
\deffact{cfg.g.vote}{14}
\deffact{cfg.runs}{15}
\deffact{code.loc.max}{2{,}756}
\deffact{code.loc.min}{615}
\deffact{code.steps.max}{43}
\deffact{code.steps.min}{17}
\deffact{code.units.max}{104}
\deffact{code.units.min}{9}
\deffact{cost.calls}{1{,}842}
\deffact{cost.usd}{96}
\deffact{cost.usd.median}{2.15}
\deffact{ex.earlier}{four}
\deffact{ex.tests}{13}
\deffact{g.lab.req.max}{12}
\deffact{g.lab.size.max}{2{,}500}
\deffact{gd.em.higher}{4}
\deffact{gd.fu.higher}{4}
\deffact{gd.pairs}{15}
\deffact{gd.pc.higher}{4}
\deffact{hc.both}{21}
\deffact{hc.conf}{25}
\deffact{hc.conf.pct}{83}
\deffact{hc.n}{30}
\deffact{hc.per}{five}
\deffact{hc.rej}{two}
\deffact{hc.unsure.all}{eight}
\deffact{hc.unsure.conf}{seven}
\deffact{loc.round}{900}
\deffact{mod.no.alias}{28}
\deffact{mod.no.music.glm.d}{45}
\deffact{mod.no.music.glm.g}{51}
\deffact{mod.no.music.hi}{96}
\deffact{mod.no.music.lo}{95}
\deffact{mod.no.text}{30}
\deffact{mod.no.type}{29}
\deffact{mod.rows.glm}{175.5}
\deffact{mod.rows.gpt}{267}
\deffact{mod.rows.opus}{254.5}
\deffact{mod.runs}{10}
\deffact{mod.tests.glm}{8}
\deffact{mod.tests.gpt}{20}
\deffact{mod.tests.opus}{12}
\deffact{mod.topk.opus}{8}
\deffact{p4.best.fu}{four}
\deffact{pair.diff.same.pct}{91}
\deffact{pair.pairs}{993}
\deffact{pair.same.lines}{383}
\deffact{runs}{42}
\deffact{sch.bl}{24}
\deffact{sch.em}{19}
\deffact{sch.fu}{27}
\deffact{sch.no}{27}
\deffact{sch.pc}{9}
\deffact{sch.sm}{19}
\deffact{sch.types}{125}
\deffact{seg.decided}{91}
\deffact{seg.groups}{104}
\deffact{seg.open}{13}
\deffact{setup.cc}{2.1.308}
\deffact{sr.all}{six}
\deffact{sr.bl}{80}
\deffact{sr.f1.bound}{89}
\deffact{sr.files}{31}
\deffact{sr.loc}{1{,}113}
\deffact{sr.no.types}{four}
\deffact{sr.no.units}{12}
\deffact{sr.others}{five}
\deffact{sr.others.bl.floor}{99}
\deffact{sr.types}{10}
\deffact{sr.units}{21}
\deffact{stab.go.em}{97, 72, and 88}
\deffact{stab.no.common}{five}
\deffact{stab.ov.cfg}{59}
\deffact{stab.ov.model}{61}
\deffact{stab.ov.rep}{76}
\deffact{stab.sp.em}{25}
\deffact{stab.sp.pc}{23}
\deffact{steps.library}{26}
\deffact{tried.disc}{34}
\deffact{tried.disc.g}{16}
\deffact{tried.disc.runs}{23}
\deffact{tried.em.max}{12}
\deffact{tried.em.median}{3}
\deffact{tried.kept}{219}
\deffact{tried.versions}{262}
\deffact{tried.wsr.ml}{12}
\deffact{tried.wsr.runs}{15}
\deffact{uc.attr.products}{24}
\deffact{uc.steps.max}{22.5}
\deffact{uc.steps.min}{20.5}
\deffact{uc.steps.products}{37}
\deffact{usd.median}{1.84}
\deffact{vote.asked.pct}{76}
\deffact{vote.steps}{1{,}038}
\deffact{vote.type.ab}{903}
\deffact{vote.type.c}{114}
\deffact{vote.type.settled}{1{,}017}
\deffact{vote.type.settled.pct}{98}
\deffact{vote.type.undecided}{21}
\deffact{vote.type.undecided.pct}{2}
\deffact{vote.typediff.pct}{23}

\lstdefinestyle{run}{basicstyle=\ttfamily\fontsize{7}{8.3}\selectfont, columns=fullflexible, keepspaces=true,
  showstringspaces=false, xleftmargin=0pt, aboveskip=0pt, belowskip=0pt, breaklines=false}

\begin{document}
\title[Agentic Data Integration: Towards Understanding Agent-generated Code]{Agentic Data Integration: Towards Understanding Agent-generated Code}
 \author[1]{Ralph Peeters}{ralph.peeters@uni-mannheim.de}{0000-0003-3174-2616}
 \author[1]{Aaron Steiner}{aaron.steiner@uni-mannheim.de}{0009-0006-6946-7057}
 \author[1]{Christian Bizer}{christian.bizer@uni-mannheim.de}{0000-0003-2367-0237}
 \affil[1]{University of Mannheim\\Data and Web Science Group\\Mannheim\\Germany}
\maketitle

\begin{abstract}
Coding agents such as Claude Code can implement end-to-end data integration pipelines and optimize them for specific data use cases. Our experiments with MaDI-Bench showed that agent-generated pipelines often outperform pipelines designed by human data engineers. But the performance of agent-generated pipelines comes at the cost of explainability: For a single use case in our experiments, an agent produced around \fact{loc.round} lines of code across dozens of files, often implementing use-case-specific variants of established data integration techniques. The coding style and the sheer volume of code make it difficult  for human data engineers to understand which data integration techniques the agent implemented and which techniques it tried and discarded in the process of implementing a pipeline.
To support data engineers in understanding agent-generated pipelines, this paper presents MaDI-Lens, a method that decomposes agent-generated code into functional units and annotates each unit with the data integration technique it implements. MaDI-Lens uses an annotation schema comprising \fact{sch.types} data integration techniques across six integration tasks: schema matching, value normalization, blocking, entity matching, correspondence clustering, and data fusion.
The method uses two LLMs to annotate the code independently of each other.
Their annotations are aligned via the lines of code that they cite, and a third LLM is consulted wherever the models segment the code differently or disagree on a technique.
We show that across \fact{runs} agent runs, the two LLMs assign the same technique to \fact{agr.final.same}\% of the functional units that both identify.
In a manual check of \fact{hc.n} sampled functional units, two human experts each confirm the assigned technique for \fact{hc.conf} of them and reject it for at most \fact{hc.rej}.
As an application example, we use MaDI-Lens to annotate the pipelines that Claude Code in combination with three different LLMs and in two agent configurations generates for the five use cases of the MaDI-Bench benchmark.
The example shows that the annotations can help data engineers to get an overview of the techniques used in a single run but also allow them to compare the combinations of techniques used across different agent configurations, LLMs, repeated runs, and use cases, and reveal which techniques an agent tried before it settled on its final pipeline.
\end{abstract}


\section{Introduction}
\label{sec:introduction}

Data integration combines records from heterogeneous data sources into a consistent dataset~\cite{doan2012principles}.
Data integration involves handling the following tasks:
\emph{schema matching} maps the attributes of the sources to a target schema~\cite{bernstein2011schema},
\emph{value normalization} translates data values into a common format, for example by converting units of measurement or replacing  synonyms~\cite{rahm2000cleaning},
\emph{blocking} selects pairs of records that may describe the same real-world entity,
\emph{entity matching} decides for each of these candidate pairs whether the two records match,
\emph{correspondence/post-clustering} turns the matching pairs into consistent groups of records~\cite{christophides2020matchig},
and \emph{data fusion} resolves data conflicts between the values of records in a group~\cite{bleiholder2009fusion}.
For each of these six tasks, a wide range of data integration techniques exists, from hand-written rules over supervised machine learning techniques, to zero-shot techniques using pre-trained models.

Large language models (LLMs) have been successfully applied to single data integration tasks~\cite{freire2025llms} such as schema matching~\cite{magneto}, value normalization~\cite{brinkmann2024normalization}, and entity matching~\cite{peeters2025entitymatchingusinglarge,wangMatchCompareSelect2025} and to configure the techniques of complete integration workflows~\cite{beyond-sql}.
Coding agents such as Claude Code go one step further: they write and execute the code of the complete pipeline themselves.
We experiment with such agents using MaDI-Bench~\cite{madibench}, a data integration benchmark that covers five end-to-end use cases and provides for evaluating the results of every task of an integration pipeline against ground truth (see \cref{tab:bench}).
We used MaDI-Bench to evaluate the performance of three integration pipelines~\cite{madibench} that implement fixed workflows, namely a pipeline engineered by humans~(P1), a best-of-breed pipeline combining established techniques from the related work~(P2), and a workflow whose techniques are configured by an LLM~(P3). Finally, we gave the use cases to the coding agent Claude Code and asked it to implement an integration pipeline from scratch~(P4).
Our experiments showed that the coding agent is competitive with the fixed pipelines and even manages to achieve the highest fusion accuracy on \fact{p4.best.fu} of the five use cases (see \cref{tab:bench} and~\cite{madibench}).

\begin{table}[tb]
\centering
\begin{tabular}{@{}lrrr@{\hspace{9pt}}rrrr@{\hspace{9pt}}rr@{}}
\toprule
 & & & & \multicolumn{4}{c}{Fusion accuracy} & \multicolumn{2}{c}{Code of P4}\\
\cmidrule(lr){5-8}\cmidrule(l){9-10}
Use case & Sources & Records & Attr. & P1 & P2 & P3 & P4 & Files & LOC\\
\midrule
Games & 3 & 74{,}951 & 10 & 53.3 & 70.2 & 71.4 & \textbf{77.8} & 45 & 748\\
Companies & 3 & 14{,}016 & 8 & 60.5 & 73.0 & 75.7 & \textbf{82.0} & 63 & 1{,}246\\
Music & 3 & 37{,}255 & 8 & 45.0 & 80.6 & 75.2 & \textbf{86.6} & 59 & 933\\
Products & 4 & 3{,}012 & 24 & 71.1 & 79.4 & 61.5 & \textbf{82.8} & 64 & 1{,}515\\
Papers & 3 & 182{,}059 & 11 & 91.1 & \textbf{93.6} & 78.4 & 85.6 & 37 & 744\\
\bottomrule
\end{tabular}

\caption{The use cases of MaDI-Bench, the fusion accuracy of the four benchmark pipelines~\cite{madibench} (best in bold), and the files and lines of code (LOC) that the coding agent (P4) wrote. LOC are counted in the last version of each file, without blank lines and comments. Code that the agent passes directly to the interpreter is treated as a temporary file.}
\label{tab:bench}
\end{table}

To the data engineer the coding agent poses a problem that does not exist with the fixed workflows: The coding agent writes a large amount (see right columns in \cref{tab:bench}) of difficult to understand code (see Fig.~\ref{fig:example} for an example) which often re-implements variants of well-known data integration techniques instead of calling existing implementations of the techniques, offered for instance by open-source libraries.
The techniques of a fixed workflow are known from its configuration, whereas the techniques that a coding agent uses need to be derived from the code that it writes.
Inspecting evaluation results such as entity matching F1 or fusion accuracy shows that the agent-implemented pipelines work quite well, but it remains unclear to the data engineer which techniques the agent implemented and which alternatives it tried and discarded on the way.
Reading the code manually also does not scale to many agent runs, and agent-written pipelines are hard to compare directly, as they distribute logic differently over files and functions.

This paper presents MaDI-Lens, a method for splitting agent-written code into functional units which are then annotated with the data integration technique that they implement.
The contributions of the paper are:
\begin{enumerate}
\item \textbf{The MaDI-Lens method} (\cref{sec:method}): The MaDI-Lens annotation method employs an annotation schema that defines \fact{sch.types} data integration techniques for the six integration tasks, and a procedure in which two LLMs independently split agent-written code into functional units and assign a technique to each of them.
Their annotations are aligned via the lines of code that they cite, and a third LLM is consulted if they disagree.
We validate the method by the agreement of the LLMs and by two human experts, who check the techniques of a sample of \fact{hc.n} annotated functional units.
\item \textbf{An application example} (\cref{sec:application}):
we annotate \fact{runs} runs in which Claude Code builds pipelines for the use cases of MaDI-Bench with three LLMs and in two agent configurations, and show systematically what the classification of the code is useful for: getting an overview of a single run, comparing agent configurations, LLMs, repeated runs, and use cases, and finding the techniques that an agent tried and discarded.
\end{enumerate}

\textbf{Resource Availability:} The annotation schema, the prompts, the annotations of the \fact{runs} runs, the sample and answers of the human check, and the code of MaDI-Lens are available at \url{https://github.com/wbsg-uni-mannheim/MaDI-Lens}.

\section{The MaDI-Lens Method}
\label{sec:method}

\begin{figure}[htb]
\centering
\includegraphics[width=\linewidth]{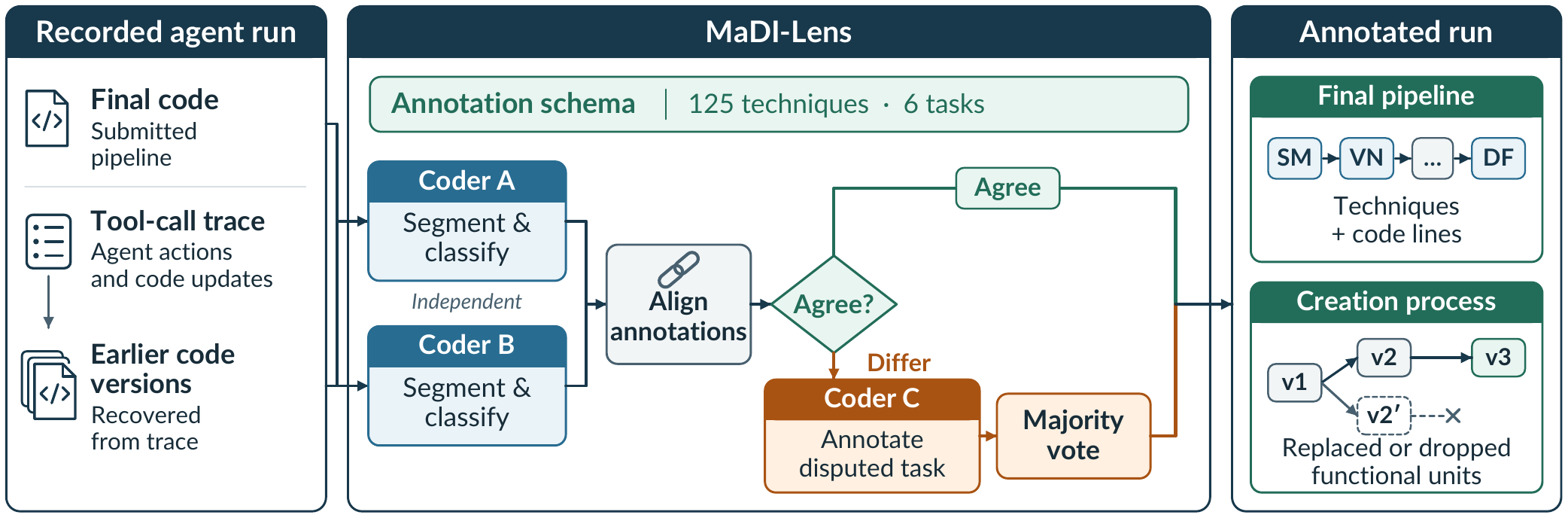}
\caption{Overview of MaDI-Lens: three LLMs annotate the code of an agent run with the techniques of the annotation schema, which yields the annotated functional units of the final pipeline and of the creation process. A and B annotate every run independently of each other. C is consulted where they differ, and the majority decides. SM, VN and DF stand for schema matching, value normalization and data fusion.}
\label{fig:overview}
\end{figure}

The input of MaDI-Lens is a recorded agent run: the final code of the pipeline, and the trace of the run, that is, the tool calls of the agent with their inputs and outputs, from which every earlier version of every file can be recovered.
The output is a list of annotated \emph{functional units} for each task (\cref{fig:overview}).
Each functional unit names the code lines that implement it and the data integration technique that these lines implement.
The functional units describe the \emph{final pipeline} of the run and its \emph{creation process}, which encompasses the versions of functional units that the agent implemented during the run and later replaced or dropped.

\subsection{Annotation Schema}
\label{sec:schema}

\begin{figure}[tb]
\centering
\includegraphics[width=\linewidth]{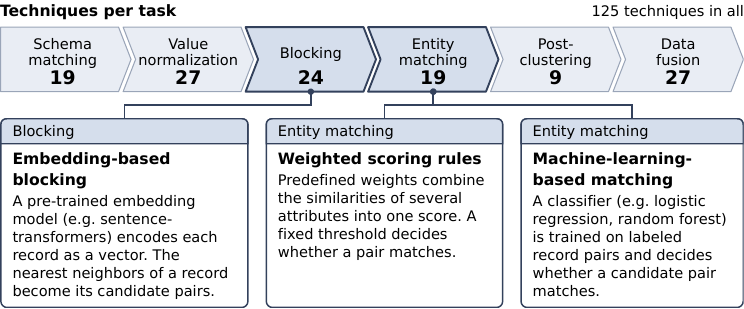}
\caption{The annotation schema: number of techniques per task, and three of the \fact{sch.types} techniques with shortened definitions.}
\label{fig:types}
\end{figure}

The annotation schema defines the data integration techniques that a functional unit of a pipeline can implement.
It contains \fact{sch.types} techniques: \fact{sch.sm} for schema matching, \fact{sch.no} for value normalization, \fact{sch.bl} for blocking, \fact{sch.em} for entity matching, \fact{sch.pc} for post-clustering, and \fact{sch.fu} for data fusion.
Each technique has a name and a definition (\cref{fig:types}), names some libraries that implement it, and draws the boundary to neighboring techniques.
We derived the techniques from textbooks and surveys of the respective fields~\cite{doan2012principles,bernstein2011schema,rahm2000cleaning,christophides2020matchig,bleiholder2009fusion}.
The complete schema\footnote{\url{https://github.com/wbsg-uni-mannheim/MaDI-Lens/tree/main/annotation_schema}} and the annotation prompts\footnote{\url{https://github.com/wbsg-uni-mannheim/MaDI-Lens/tree/main/prompts/coders}} are available in our repository.

\subsection{Annotation Process}
\label{sec:annotation}

The annotation is made by LLMs, which we call \emph{coders} after the term from content analysis~\cite{krippendorff2018content}, where coders divide a text into units and assign each unit a category of a predefined scheme.
A coder annotates one task of one run in two stages. First, it annotates the final pipeline: it receives the final code of the run with line numbers and the techniques of the task, segments the code into functional units and classifies each of them. Second, it annotates the creation process: it receives its own list of functional units and the complete trace of the run, and returns the versions of functional units that the agent replaced, also by another technique, or dropped.
The coders see neither the evaluation results of the pipeline nor the ground truth of the benchmark.

\textbf{Segmentation into Functional Units:}
The coder first identifies the functional units of the data integration task in the final code.
A functional unit is the code that applies one data integration technique to make one decision of the task, for example which candidate pairs match or which value a fused record gets.
It does not have to coincide with a function or a file of the agent: the coder cites the lines that make the decision as line ranges, which can lie in several functions and files.
A fallback, in contrast, is a functional unit of its own, because it decides the cases that the first one leaves undecided: a majority vote over the values of the sources and the source order that breaks its ties are two functional units.
In value normalization and data fusion, one functional unit covers all attributes that the same code handles in the same way: a date parser that the code applies to three date attributes is one functional unit, and a separate mapping table for a fourth attribute is a second one.

\textbf{Classification of Functional Units:}
The coder assigns exactly one technique of the annotation schema to each functional unit, or states that none fits.
As further \emph{properties}, it records whether the agent implemented the technique itself or a library call makes the decision, and the amount of agent-written decision logic: the number of written rules, such as conditions, weights, and thresholds, and of features defined for a learned model.

\textbf{Self-review and creation process:}
The first stage ends with a self-review, in which the coder checks its own list of functional units against five questions, for example whether an \emph{entry} of this list has to be split or merged, and returns the corrected list.
In the second stage, an earlier version of a functional unit from the creation process gets an entry only if it differs from its successor in the technique, in who implements it, or in its written rules or features.

\begin{figure}[tb]
\centering
\includegraphics[width=\linewidth]{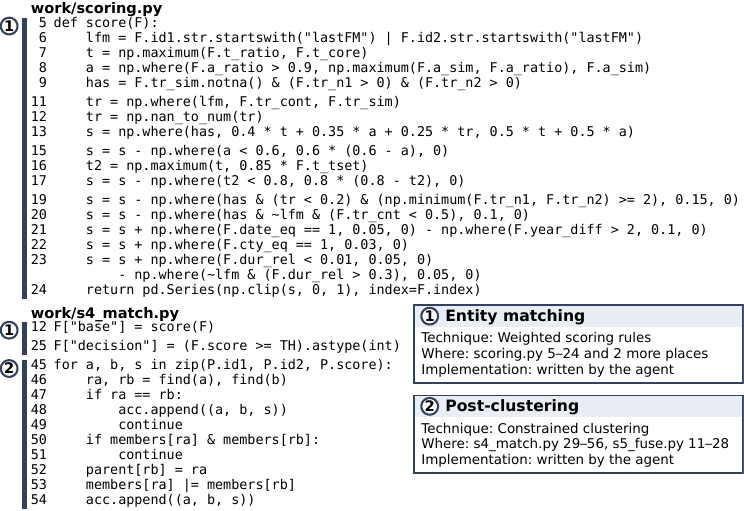}
\caption{Example annotation of entity matching and post-clustering in one run: code of the agent (comments omitted) and the two annotated functional units. The bars mark the code lines that each of them cites.}
\label{fig:example}
\end{figure}

The code of the agent in \cref{fig:example} is hard to grasp at a glance: it scores every candidate pair with weighted similarities, bonuses, and penalties, accepts the pairs above a threshold, and clusters them greedily without joining two records of the same source.
The annotation reduces it to two techniques: \emph{weighted scoring rules}, whose code lies in three files and contains \fact{ex.tests} agent-written rules, and \emph{constrained clustering}.
The creation process adds that the agent rewrote its scoring rules \fact{ex.earlier} times without changing the technique.

\subsection{Combining the Annotations of the Coders}
\label{sec:combining}

We use three LLM coders in MaDI-Lens: Muse Ember~(A), Qwen~3.8 Flash~(B), and Gemini~4 Hydrogen~(C).
A and B annotate every run independently of each other.
As each coder segments the code on its own, their entries have to be aligned before the techniques can be compared.

\textbf{Alignment by cited lines:}
Two entries describe the same piece of the pipeline if they cite overlapping code lines.
We connect all entries of A and B whose lines overlap and pair the connected entries one to one, starting with the highest overlap (Jaccard coefficient of the cited lines).
Paired entries do not have to cite the same lines, as one coder may, for example, include helper code that the other leaves out: the pair becomes one functional unit of the annotation, which keeps the lines that coder A cites.
The coders can also segment the code differently, so that one describes as one functional unit what the other divides into several.
Finally, an entry of one coder can overlap with no entry of the other.

\textbf{Resolving differences:}
If A and B differ in the technique of a pair, in another property of an entry, or in the segmentation, coder C annotates the same task of the run.
If A and B differ in the technique, the annotation keeps the one that C shares with one of them: for the first functional unit of \cref{fig:example}, A and C chose weighted scoring rules and B collective entity matching.
The other properties and the segmentation are decided in the same way.
For the clustering code of \cref{fig:example}, A returned two entries, whereas B and C describe it as one functional unit.
An entry that only A or only B returned is kept if C also returns an entry for the same lines.
C does not settle every case: it can name a third technique, divide the code in a third way, or contradict a technique on which A and B agree.
In these cases, we do not choose one of the answers.
A functional unit with an undecided technique stays in the annotation without a technique.
Code with an undecided segmentation is not divided into functional units, but the techniques that at least two coders assign to it still count as techniques of the run.
Both cases are rare (\cref{sec:setup}).
The entries of the creation process are combined in the same way.
As an earlier version during the creation process is no longer part of the final code, two entries are paired here if they name the same tool call, with which the agent wrote the version, and the same file and function.

\subsection{Validation}
\label{sec:validation}

We validate MaDI-Lens on the \fact{runs} agent runs of \cref{sec:application} by the agreement between the coders and by a check of a sample of annotated functional units by two human annotators.

\begin{table}[htb]
\centering
{\small\setlength{\tabcolsep}{4.2pt}
\begin{tabular}{@{}l@{\hspace{8pt}}rrrrr@{\hspace{14pt}}rrrrr@{}}
\toprule
 & \multicolumn{5}{c}{Final pipeline} & \multicolumn{5}{c}{Creation process}\\
\cmidrule(lr){2-6}\cmidrule(l){7-11}
Task & A & B & Pairs & Dice & Same & A & B & Pairs & Dice & Same\\
\midrule
Schema matching & 42 & 46 & 42 & 0.95 & 98\% & 0 & 8 & 0 & -- & --\\
Value normalization & 486 & 567 & 472 & 0.90 & 94\% & 63 & 80 & 51 & 0.71 & 82\%\\
Blocking & 169 & 170 & 165 & 0.97 & 93\% & 5 & 6 & 1 & 0.18 & 100\%\\
Entity matching & 61 & 61 & 56 & 0.92 & 91\% & 129 & 150 & 102 & 0.73 & 98\%\\
Post-clustering & 61 & 60 & 52 & 0.86 & 96\% & 37 & 52 & 36 & 0.81 & 94\%\\
Data fusion & 214 & 228 & 206 & 0.93 & 87\% & 21 & 35 & 19 & 0.68 & 95\%\\
\midrule
All tasks & 1{,}033 & 1{,}132 & 993 & 0.92 & 93\% & 255 & 331 & 209 & 0.71 & 93\%\\
\bottomrule
\end{tabular}
}

\caption{Agreement of the coders A and B before C is consulted, for the functional units of the final pipelines and of the creation process: entries of A and of B, paired entries, Dice coefficient of the pairing ($2 \cdot \text{pairs} / (\text{A} + \text{B})$), and share of the pairs with the same technique.}
\label{tab:agreement}
\end{table}

\textbf{Agreement of the coders:}
\Cref{tab:agreement} reports how far A and B agree before C is consulted.
For the final pipelines, they identify largely the same functional units (Dice coefficient \fact{agr.final.dice}) and assign the same technique to \fact{agr.final.same}\% of those that both identify, \fact{agr.final.same.min}\% to \fact{agr.final.same.max}\% per task.
Computed within each task, Cohen's $\kappa$~\cite{cohen1960kappa} lies between \fact{agr.kappa.min} and \fact{agr.kappa.max}.
Both entries cite exactly the same lines in only \fact{pair.same.lines} of the \fact{pair.pairs} pairs, and the coders assign the same technique to \fact{pair.diff.same.pct}\% of the other pairs as well, which supports treating entries with overlapping lines as the same functional unit.
For the creation process, the coders agree less on which changes of the code count as a new version of a functional unit (Dice coefficient \fact{agr.earlier.dice}), but where both report a version, they assign the same technique in \fact{agr.earlier.same}\% of the cases.

\textbf{Check by human annotators:}
Two of the authors checked a sample of \fact{hc.n} functional units of the final pipelines, \fact{hc.per} per task and with different techniques where the task has them.
For each functional unit, they saw the cited code lines, the technique that MaDI-Lens assigned, and the definitions of the techniques of the task, and they confirmed the technique, rejected it and named an alternative, or stated that they could not tell from the code.
Each of them confirmed the technique of \fact{hc.conf} of the \fact{hc.n} functional units (\fact{hc.conf.pct}\%), and both of them that of \fact{hc.both}.
One annotator rejected the technique of \fact{hc.rej} functional units.
For the other functional units, the annotators could not tell from the code, and in \fact{hc.unsure.conf} of these \fact{hc.unsure.all} cases the other annotator confirmed the technique.

\section{Application Example}
\label{sec:application}

In this section, we demonstrate the usefulness of MaDI-Lens annotations by applying the method to runs in which the coding agent Claude Code solves the five use cases of MaDI-Bench with three LLMs across two agent configurations.

\subsection{Setup}
\label{sec:setup}

\textbf{Agent and LLMs:}
All runs use the coding agent Claude Code (version \fact{setup.cc}) with one of three LLMs: Claude Opus~5.5 by Anthropic, GPT-6.1~Sol by OpenAI, and GLM-5.3-Flash by Z.ai, referred to as Opus, GPT, and GLM.
For each use case, the agent receives the source tables, the target schema, and the expected value taxonomies of the benchmark, but none of the labeled data of the benchmark.
It works in a sandbox with a GPU, in which it can install Python packages and compute text embeddings through an embedding API.
It cannot search or browse the web.

\textbf{Agent Configurations:}
In the \emph{Default} configuration, the agent receives nothing but the use case.
In the \emph{Guided} configuration, it additionally receives eight skill files and access to a labeling service for entity matching.
A skill file is a short guide that the agent is instructed to consult when performing the corresponding task.
Six of them describe suitable techniques, typical errors, and checks for one task each, and the seventh describes how to diagnose the errors of a pipeline.
The guidance pushes the agent towards employing supervised entity matching techniques: the skill file for entity matching states that a trained matcher often outperforms hand-set thresholds and instructs the agent to request labels early.
The labeling service allows the agent to request a specific amount of labeled record pairs to be used for training or validation. The record pairs are assembled using the method described in~\cite{steiner2026labeling} and are labeled by an LLM as match or non-match. 
An agent can send up to \fact{g.lab.req.max} requests per run with up to \fact{g.lab.size.max} pairs each.
The skill files are available in our repository.\footnote{\url{https://github.com/wbsg-uni-mannheim/MaDI-Lens/tree/main/agent/skills_guided}}

\begin{figure}[p]
\centering
\includegraphics[width=\linewidth]{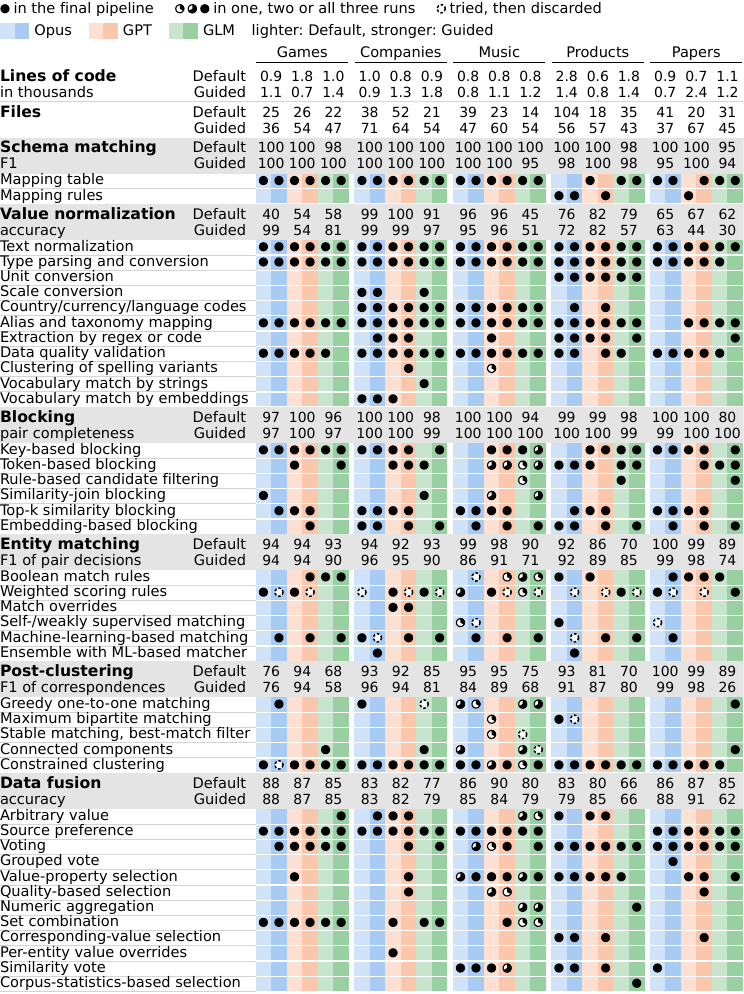}
\caption{Techniques of the \fact{runs} runs. In each use case, the columns show Opus, GPT, and GLM, each first in the Default and then in the Guided configuration. A Music column stands for three runs. The top rows give the code size, the grey rows each task's result on the test sets in \%, for Music as averages.}
\label{fig:a}
\end{figure}

\textbf{Runs, Outputs and Results:}
We analyze \fact{runs} runs.
We ran every combination of use case, LLM, and agent configuration once, except for the use case Music, for which we ran each combination \fact{b.times} to test stability.
\Cref{fig:a} shows the techniques of all runs and the result of each task on the test sets of MaDI-Bench~\cite{madibench}.
Where we count runs across use cases, we count one run per combination, on Music the first one.
In these \fact{a.runs} runs, the agents wrote between \fact{code.loc.min} and \fact{code.loc.max} lines of code in \fact{code.units.min} to \fact{code.units.max} files per run.

\textbf{Annotation of the Runs:}
We annotate all \fact{runs} runs with the three coders of \cref{sec:combining}.
For the final pipelines, C was consulted for \fact{vote.asked.pct}\% of the combinations of run and task, because a single difference between A and B in the segmentation or in one property of an entry suffices to trigger it.
A and B assign different techniques to a paired entry in only \fact{vote.typediff.pct}\% of the combinations.
The segmentation of C decided \fact{seg.decided} of the \fact{seg.groups} groups of overlapping entries that A and B segment differently, and the segmentation of the other \fact{seg.open} groups stays undecided.
The resulting annotation of the final pipelines consists of \fact{vote.steps} functional units, between \fact{code.steps.min} and \fact{code.steps.max} per run.
The technique is settled for \fact{vote.type.settled} of them (\fact{vote.type.settled.pct}\%), for \fact{vote.type.ab} by the agreement of A and B and for \fact{vote.type.c} together with C, and stays undecided for the other \fact{vote.type.undecided} (\fact{vote.type.undecided.pct}\%).
In total, annotating the final pipelines and the creation processes of the runs took \fact{cost.calls} LLM calls and cost \fact{cost.usd}~USD, a median of \fact{cost.usd.median}~USD per run, compared with a median LLM cost of \fact{usd.median}~USD for an agent run itself.

\subsection{Analysis of the Runs}
\label{sec:analysis}

\textbf{Overview of a Single Run:}
The second column from the right in \cref{fig:a} is the Default run of GLM on Papers, in which the agent wrote \fact{sr.loc} lines of code in \fact{sr.files} files.
The annotation reduces the final code of this run to \fact{sr.units} functional units of \fact{sr.types} techniques: a mapping table, \fact{sr.no.types} normalization techniques in \fact{sr.no.units} functional units, token-based blocking, Boolean match rules, constrained clustering, and fusion by source preference and voting.
Its candidate pairs contain only \fact{sr.bl}\% of the matching pairs, which limits the F1 of the pair decisions to \fact{sr.f1.bound}\%.
The annotation explains this result: the run blocks with token-based blocking alone, whereas the other \fact{sr.others} runs on Papers combine key-based blocking with at least one further blocking technique and reach a pair completeness of more than \fact{sr.others.bl.floor}\%.
Without the annotation, finding this difference would require reading the blocking code of all \fact{sr.all} runs.

\textbf{Comparison of Agent Configurations:}
The configurations differ most in entity matching (\cref{fig:a}).
Of the \fact{cfg.runs} Default runs, \fact{cfg.d.rules} match with rules alone, \fact{cfg.d.wsr} with weighted scoring rules and \fact{cfg.d.bool} with Boolean match rules.
Of the \fact{cfg.runs} Guided runs, \fact{cfg.g.sup} end with a matcher that is trained on labeled record pairs, \fact{cfg.g.ml} with machine-learning-based matching and \fact{cfg.g.ens} with an ensemble that contains such a matcher.
The guidance also affects other tasks: \fact{cfg.g.emb} Guided but only \fact{cfg.d.emb} Default runs use embedding-based blocking, and \fact{cfg.g.vote} Guided compared with \fact{cfg.d.vote} Default runs fuse values by voting.
The skill files mention both techniques, so the annotation shows that the agents follow the skill files in the Guided configuration.
Set next to the result values, the annotation shows that the change of techniques does not lead to consistently better results.
Among the \fact{gd.pairs} pairs of a Guided and a Default run with the same use case and LLM in \cref{fig:a}, the Guided run has the higher F1 of the pair decisions in \fact{gd.em.higher}, of the final correspondences in \fact{gd.pc.higher}, and the higher fusion accuracy in \fact{gd.fu.higher}.

\textbf{Comparison of LLMs:}
The three LLMs prefer different techniques (\cref{fig:a}).
All \fact{mod.runs} runs of GPT and \fact{mod.topk.opus} runs of Opus use top-k similarity blocking, whereas no run of GLM does.
The annotation also shows where the technique does not explain a difference.
In value normalization, all three LLMs combine largely the same techniques: text normalization (\fact{mod.no.text} of the \fact{a.runs} runs), type parsing and conversion (\fact{mod.no.type}), and alias and taxonomy mapping (\fact{mod.no.alias}).
Nevertheless, their results differ: on Music, for example, the average accuracy is \fact{mod.no.music.lo}\% to \fact{mod.no.music.hi}\% for Opus and GPT, but \fact{mod.no.music.glm.d}\% and \fact{mod.no.music.glm.g}\% for GLM (grey rows of \cref{fig:a}).
Here, the further properties of the functional units help: the tables that GLM types into its functional units for value normalization hold a median of \fact{mod.rows.glm} rows per run (Opus \fact{mod.rows.opus}, GPT \fact{mod.rows.gpt}), and its matching rules consist of a median of \fact{mod.tests.glm} conditions, weights, and thresholds (Opus \fact{mod.tests.opus}, GPT \fact{mod.tests.gpt}).
The LLMs thus differ not only in the techniques that they choose, but also in how elaborately they implement the same technique.

\textbf{Stability of Repeated Runs:}
In the repeated runs on Music (\cref{fig:a}), all \fact{b.runs} runs map the schemata with a mapping table, and \fact{stab.no.common} normalization techniques appear in every run.
In the other four tasks, the repeats mostly diverge.
Over all tasks, two repeats share on average \fact{stab.ov.rep}\% of their techniques (Jaccard coefficient), compared with \fact{stab.ov.model}\% for two Music runs with different LLMs in the same configuration and \fact{stab.ov.cfg}\% for two runs with the same LLM in different configurations.
Repeats are thus more alike than runs with another LLM or configuration, but about a quarter of their techniques differ, so conclusions from a single agent run have to be treated with care~\cite{bertran2026manyanalysts}.
The results vary as well: the three runs of a combination lie up to \fact{stab.sp.em} percentage points apart in entity matching and \fact{stab.sp.pc} in post-clustering.
The three Guided runs of Opus use the same techniques in blocking and entity matching, and yet the F1 of their pair decisions is \fact{stab.go.em}\%. The spread does not come from the choice of the technique, but from how it is implemented and trained.

\textbf{Comparison of Use Cases:}
Some techniques are tied to the data of a use case (\cref{fig:a}).
Unit conversion appears in all six runs on Products, whose target schema holds measurements such as storage sizes, dimensions, and weights, and in no other run.
The fusion techniques follow the use case as well: all runs on Games, Companies, Music, and Papers use source preference for at least one attribute, whereas no run on Products does and all six decide by voting.
Products, the use case with four sources and \fact{uc.attr.products} target attributes, also has the largest pipelines: a median of \fact{uc.steps.products} functional units, compared with \fact{uc.steps.min} to \fact{uc.steps.max} for the other use cases, mostly due to value normalization.

\textbf{Techniques Tried and Discarded:}
\Cref{fig:a} marks the techniques that a run tried and discarded with dashed circles.
The \fact{runs} runs contain \fact{tried.versions} earlier versions of functional units.
Half of them belong to entity matching: every run revised its matcher, a median of \fact{tried.em.median} and up to \fact{tried.em.max} times.
Most revisions stay within a technique: in \fact{tried.kept} of the \fact{tried.versions} versions, the technique is also part of the final pipeline, that is, the agent refines its rules or features.
In \fact{tried.disc} versions, in contrast, the agent tried a technique that its final pipeline no longer contains.
This happens in \fact{tried.disc.runs} runs, \fact{tried.disc.g} of them Guided, and only in entity matching and post-clustering.
Weighted scoring rules are discarded most often, in \fact{tried.wsr.runs} runs, of which \fact{tried.wsr.ml} end with machine-learning-based matching.

\section{Related Work}
\label{sec:related}

\textbf{LLMs and Agents for Data Integration:}
LLMs were first applied to single data integration tasks such as entity matching~\cite{narayan2022wrangle,peeters2025entitymatchingusinglarge} and later to complete pipelines, where they configure the techniques of a fixed workflow~\cite{beyond-sql}.
Agents, in contrast, plan their actions themselves.
They have been proposed for data harmonization~\cite{santos2025harmonia} and entity resolution~\cite{papadakis2026agenticer}, and Zhu~et~al.~\cite{data-agents-survey} classify data agents by their level of autonomy.

\textbf{Analysis of Agent Runs:}
Studies of software engineering agents analyze the trajectories, decisions, and failures of agents~\cite{liu2026processcentric,ceka2026traceability,chen2026beyondfinalcode,zhao2026failure,mehtiyev2026beyond,cemri2025mast}, TraceML labels the code versions of agents that develop machine learning models~\cite{yan2026traceml}, and Kirgis~et~al.~\cite{kirgis2026loganalysis} argue that the analysis of logs is necessary for a credible evaluation of agents.
Unlike these studies, which label actions, failure modes, or whole code versions, MaDI-Lens divides the code into functional units and assigns each of them a data integration technique.
Tools such as mlinspect~\cite{grafberger2021mlinspect} instrument the calls of known libraries. In our runs only \fact{steps.library} of the \fact{vote.steps} functional units call methods in external libraries while the rest (re-)implements the methods.

\textbf{LLMs as Annotators:}
LLMs can take over part of the manual annotation of software artifacts~\cite{ahmed2025annotation}, although their agreement with people varies by task~\cite{wang2025llmjudge}.
We follow the advice to use a panel of diverse models~\cite{verga2024juries}, to report models and prompts, and to validate against people~\cite{baltes2026guidelines}.

\section{Conclusion}
\label{sec:conclusion}

This paper presented MaDI-Lens, a method that classifies the code that coding agents write for data integration tasks to deal with their overwhelming output.
Two LLMs divide the code of a run into functional units and assign each of them one of \fact{sch.types} techniques, and a third LLM is consulted where the two differ.
On \fact{runs} agent runs, the two LLMs identify largely the same functional units and assign the same technique to \fact{agr.final.same}\% of them, and two human experts each confirmed the assigned technique for \fact{hc.conf.pct}\% of \fact{hc.n} sampled functional units.
The application example further showed that MaDI-Lens is useful: the annotations explain a weak result of a single run by the techniques that the run uses and show that agents with skill files and a labeling service which are guided towards supervised entity matching tend to replace matching rules by trained matchers. It further showed that LLMs prefer different techniques.
We further observed that repeated runs share only \fact{stab.ov.rep}\% of their techniques, and that the agents adapt normalization and fusion to the use case as well as refine the techniques they use over multiple rounds during the creation process.


\printbibliography

@book{doan2012principles,
    author    = {Doan, AnHai and Halevy, Alon and Ives, Zachary},
    title     = {Principles of Data Integration},
    publisher = {Morgan Kaufmann},
    year      = {2012}
}

@article{bernstein2011schema,
    author  = {Bernstein, Philip A. and Madhavan, Jayant and Rahm, Erhard},
    title   = {{Generic Schema Matching, Ten Years Later}},
    journal = {Proceedings of the VLDB Endowment},
    volume  = {4},
    number  = {11},
    pages   = {695--701},
    year    = {2011}
}

@article{christophides2020matchig,
    author  = {Christophides, Vassilis and Efthymiou, Vasilis and Palpanas, Themis and Papadakis, George and Stefanidis, Kostas},
    title   = {{An Overview of End-to-End Entity Resolution for Big Data}},
    journal = {ACM Computing Surveys},
    volume  = {53},
    number  = {6},
    pages   = {1--42},
    year    = {2020}
}

@article{bleiholder2009fusion,
    author  = {Bleiholder, Jens and Naumann, Felix},
    title   = {{Data Fusion}},
    journal = {ACM Computing Surveys},
    volume  = {41},
    number  = {1},
    pages   = {1--41},
    year    = {2009}
}

@article{rahm2000cleaning,
    author  = {Rahm, Erhard and Do, Hong Hai},
    title   = {{Data Cleaning: Problems and Current Approaches}},
    journal = {IEEE Data Engineering Bulletin},
    volume  = {23},
    number  = {4},
    pages   = {3--13},
    year    = {2000}
}

@inproceedings{beyond-sql,
    author    = {Steiner, Aaron and Bizer, Christian},
    title     = {{Automatic End-to-End Data Integration using Large Language Models}},
    booktitle = {2026 IEEE 42nd International Conference on Data Engineering Workshops (ICDEW)},
    publisher = {IEEE},
    year      = {2026},
    pages     = {142--150},
    doi       = {10.1109/ICDEW71238.2026.00037}
}

@online{madibench,
  author      = {Steiner, Aaron and Peeters, Ralph and Bizer, Christian},
  title       = {{MaDI-Bench}: An End-to-End Data Integration Benchmark},
  year        = {2026},
  eprint      = {2606.30371v2},
  eprinttype  = {arXiv},
  eprintclass = {cs.DB},
}

@online{steiner2026labeling,
  author      = {Steiner, Aaron and Bizer, Christian},
  title       = {Labeling Training Data for Entity Matching Using Large Language Models},
  year        = {2026},
  eprint      = {2606.28823},
  eprinttype  = {arXiv},
  eprintclass = {cs.CL},
}

@inproceedings{santos2025harmonia,
  author      = {Santos, A{\'e}cio and Pena, Eduardo H. M. and Lopez, Roque and Freire, Juliana},
  title       = {Interactive Data Harmonization with {LLM} Agents: Opportunities and Challenges},
  booktitle   = {Novel Optimizations for Visionary {AI} Systems ({NOVAS} '25)},
  year        = {2025},
  eprint      = {2502.07132},
  eprinttype  = {arXiv},
}

@online{papadakis2026agenticer,
  author      = {Papadakis, George and Korovesis, Panos and Koubarakis, Manolis and Palpanas, Themis},
  title       = {{AgenticER}: The Next Frontier in Entity Resolution},
  year        = {2026},
  eprint      = {2607.27435},
  eprinttype  = {arXiv},
  eprintclass = {cs.DB},
}

@online{data-agents-survey,
  author      = {Zhu, Yizhang and Wang, Liangwei and Yang, Chenyu and Lin, Xiaotian and Li, Boyan and Zhou, Wei and Liu, Xinyu and Peng, Zhangyang and Luo, Tianqi and Li, Yu and Chai, Chengliang and Chen, Chong and Di, Shimin and Fan, Ju and Sun, Ji and Tang, Nan and Tsung, Fugee and Wang, Jiannan and Wu, Chenglin and Xu, Yanwei and Zhang, Shaolei and Zhang, Yong and Zhou, Xuanhe and Li, Guoliang and Luo, Yuyu},
  title       = {A Survey of Data Agents: Emerging Paradigm or Overstated Hype?},
  year        = {2025},
  eprint      = {2510.23587},
  eprinttype  = {arXiv},
  eprintclass = {cs.DB},
}

@article{liu2026processcentric,
  author       = {Liu, Shuyang and Chen, Yang and Krishna, Rahul and Sinha, Saurabh and Ganhotra, Jatin and Jabbarvand, Reyhaneh},
  title        = {Process-Centric Analysis of Agentic Software Systems},
  journaltitle = {Proceedings of the ACM on Programming Languages},
  volume       = {10},
  number       = {OOPSLA1},
  pages        = {1961--1988},
  year         = {2026},
  doi          = {10.1145/3798271},
}

@article{ceka2026traceability,
  author       = {Ceka, Ira and Mitchell, Hailie and Pujar, Saurabh and Buratti, Luca and Ramji, Shyam and Yang, Junfeng and Kaiser, Gail and Ray, Baishakhi},
  title        = {Understanding Automated Program Repair Agents through the Lens of Traceability: An Empirical Study},
  journaltitle = {Proceedings of the ACM on Software Engineering},
  volume       = {3},
  number       = {ISSTA},
  pages        = {4450--4473},
  year         = {2026},
  doi          = {10.1145/3832285},
}

@inproceedings{chen2026beyondfinalcode,
  author    = {Chen, Zhi and Ma, Wei and Jiang, Lingxiao},
  title     = {Beyond Final Code: A Process-Oriented Error Analysis of Software Development Agents in Real-World {GitHub} Scenarios},
  booktitle = {Proceedings of the 2026 IEEE/ACM 48th International Conference on Software Engineering},
  pages     = {1532--1544},
  year      = {2026},
  publisher = {ACM},
  doi       = {10.1145/3744916.3773140},
}

@online{zhao2026failure,
  author      = {Zhao, Xiangxin and Li, Han and Li, Shuaiting and Zhao, Tianyi and Barr, Earl T. and Sarro, Federica and Ye, He},
  title       = {Failure is a Process: The Anatomy of {CLI} Coding Agent Trajectories},
  year        = {2026},
  eprint      = {2607.09510},
  eprinttype  = {arXiv},
  eprintclass = {cs.SE},
}

@online{mehtiyev2026beyond,
  author      = {Mehtiyev, Tural and Assun{\c{c}}{\~a}o, Wesley},
  title       = {Beyond Resolution Rates: Behavioral Drivers of Coding Agent Success and Failure},
  year        = {2026},
  eprint      = {2604.02547},
  eprinttype  = {arXiv},
  eprintclass = {cs.SE},
}

@inproceedings{cemri2025mast,
  author    = {Cemri, Mert and Pan, Melissa Z. and Yang, Shuyi and Agrawal, Lakshya A. and Chopra, Bhavya and Tiwari, Rishabh and Keutzer, Kurt and Parameswaran, Aditya and Klein, Dan and Ramchandran, Kannan and Zaharia, Matei and Gonzalez, Joseph E. and Stoica, Ion},
  title     = {Why Do Multi-Agent {LLM} Systems Fail?},
  booktitle = {Advances in Neural Information Processing Systems 38},
  publisher = {Curran Associates, Inc.},
  pages     = {135676--135729},
  year      = {2025},
  doi       = {10.52202/085713-4082},
}

@inproceedings{yan2026traceml,
  author      = {Yan, Jiarui and Sun, Weiwei and Li, Sijie and Li, Wenhan and Yang, Yiming},
  title       = {{TraceML}: What Auto-Research Agents Miss in Long-Horizon {ML} Development},
  booktitle   = {The Fortieth Annual Conference on Neural Information Processing Systems ({NeurIPS}), Evaluations and Datasets Track},
  year        = {2026},
  eprint      = {2608.26086},
  eprinttype  = {arXiv},
  eprintclass = {cs.LG},
}

@online{kirgis2026loganalysis,
  author      = {Kirgis, Peter and Kapoor, Sayash and Rabanser, Stephan and Nadgir, Nitya and Ududec, Cozmin and Dubois, Magda and Allaire, JJ and Stosz, Conrad and Hobbhahn, Marius and Steinhardt, Jacob and Narayanan, Arvind},
  title       = {Log Analysis Is Necessary for Credible Evaluation of {AI} Agents},
  year        = {2026},
  eprint      = {2605.08545},
  eprinttype  = {arXiv},
  eprintclass = {cs.AI},
}

@article{bertran2026manyanalysts,
  author       = {Bertran, Martin and Fogliato, Riccardo and Wu, Zhiwei Steven},
  title        = {Many {AI} Analysts, One Dataset: Navigating the Agentic Data Science Multiverse},
  journaltitle = {Proceedings of the National Academy of Sciences},
  volume       = {123},
  number       = {29},
  pages        = {Article e2606495123},
  year         = {2026},
  doi          = {10.1073/pnas.2606495123},
}

@inproceedings{ahmed2025annotation,
  author    = {Ahmed, Toufique and Devanbu, Premkumar and Treude, Christoph and Pradel, Michael},
  title     = {Can {LLMs} Replace Manual Annotation of Software Engineering Artifacts?},
  booktitle = {2025 IEEE/ACM 22nd International Conference on Mining Software Repositories (MSR)},
  pages     = {526--538},
  year      = {2025},
  publisher = {IEEE},
  doi       = {10.1109/MSR66628.2025.00086},
}

@article{wang2025llmjudge,
  author       = {Wang, Ruiqi and Guo, Jiyu and Gao, Cuiyun and Fan, Guodong and Chong, Chun Yong and Xia, Xin},
  title        = {Can {LLMs} Replace Human Evaluators? An Empirical Study of {LLM}-as-a-Judge in Software Engineering},
  journaltitle = {Proceedings of the ACM on Software Engineering},
  volume       = {2},
  number       = {ISSTA},
  pages        = {1955--1977},
  year         = {2025},
  doi          = {10.1145/3728963},
}

@online{verga2024juries,
  author      = {Verga, Pat and Hofst{\"a}tter, Sebastian and Althammer, Sophia and Su, Yixuan and Piktus, Aleksandra and Arkhangorodsky, Arkady and Xu, Minjie and White, Naomi and Lewis, Patrick},
  title       = {Replacing Judges with Juries: Evaluating {LLM} Generations with a Panel of Diverse Models},
  year        = {2024},
  eprint      = {2404.18796},
  eprinttype  = {arXiv},
  eprintclass = {cs.CL},
}

@article{baltes2026guidelines,
  author       = {Baltes, Sebastian and Angermeir, Florian and Arora, Chetan and Mu{\~n}oz Bar{\'o}n, Marvin and Chen, Chunyang and B{\"o}hme, Lukas and Calefato, Fabio and Ernst, Neil and Falessi, Davide and Fitzgerald, Brian and Fucci, Davide and He, Junda and Treude, Christoph and Kalinowski, Marcos and Lambiase, Stefano and Russo, Daniel and Lungu, Mircea and Martinez Montes, Cristina and Prechelt, Lutz and Ralph, Paul and van Tonder, Rijnard and Wagner, Stefan},
  title        = {Guidelines for Empirical Studies in Software Engineering Involving Large Language Models},
  journaltitle = {Empirical Software Engineering},
  volume       = {32},
  number       = {2},
  pages        = {Article 64},
  year         = {2027},
  doi          = {10.1007/s10664-026-10922-3},
}

@article{narayan2022wrangle,
  author       = {Narayan, Avanika and Chami, Ines and Orr, Laurel and R{\'e}, Christopher},
  title        = {Can Foundation Models Wrangle Your Data?},
  journaltitle = {Proceedings of the VLDB Endowment},
  volume       = {16},
  number       = {4},
  pages        = {738--746},
  year         = {2022},
  doi          = {10.14778/3574245.3574258},
}

@inproceedings{peeters2025entitymatchingusinglarge,
  author    = {Peeters, Ralph and Steiner, Aaron and Bizer, Christian},
  title     = {Entity Matching using Large Language Models},
  booktitle = {Proceedings of the 28th International Conference on Extending Database Technology (EDBT)},
  publisher = {OpenProceedings.org},
  pages     = {529--541},
  year      = {2025},
}

@inproceedings{grafberger2021mlinspect,
  author    = {Grafberger, Stefan and Guha, Shubha and Stoyanovich, Julia and Schelter, Sebastian},
  title     = {{MLINSPECT}: A Data Distribution Debugger for Machine Learning Pipelines},
  booktitle = {Proceedings of the 2021 International Conference on Management of Data (SIGMOD)},
  publisher = {ACM},
  pages     = {2736--2739},
  year      = {2021},
  doi       = {10.1145/3448016.3452759},
}

@book{krippendorff2018content,
  author    = {Krippendorff, Klaus},
  title     = {Content Analysis: An Introduction to Its Methodology},
  edition   = {4},
  publisher = {SAGE Publications},
  address   = {Thousand Oaks},
  year      = {2018},
}

@article{cohen1960kappa,
  author       = {Cohen, Jacob},
  title        = {A Coefficient of Agreement for Nominal Scales},
  journaltitle = {Educational and Psychological Measurement},
  volume       = {20},
  number       = {1},
  pages        = {37--46},
  year         = {1960},
  doi          = {10.1177/001316446002000104},
}

@article{freire2025llms,
  author       = {Freire, Juliana and Fan, Grace and Feuer, Benjamin and Koutras, Christos and Liu, Yurong and Pena, Eduardo and Santos, A{\'e}cio and Silva, Cl{\'a}udio and Wu, Eden},
  title        = {Large Language Models for Data Discovery and Integration: Challenges and Opportunities},
  journaltitle = {IEEE Data Engineering Bulletin},
  volume       = {49},
  number       = {1},
  pages        = {3--31},
  year         = {2025},
}

@article{magneto,
  author    = {Liu, Yurong and Pena, Eduardo H. M. and Santos, A{\'e}cio and Wu, Eden and Freire, Juliana},
  title     = {{Magneto: Combining Small and Large Language Models for Schema Matching}},
  journal   = {Proceedings of the VLDB Endowment},
  volume    = {18},
  number    = {8},
  pages     = {2681--2694},
  year      = {2025},
  doi       = {10.14778/3742728.3742757},
}

@inproceedings{brinkmann2024normalization,
  author    = {Brinkmann, Alexander and Baumann, Nick and Bizer, Christian},
  title     = {Using {LLMs} for the Extraction and Normalization of Product Attribute Values},
  booktitle = {Advances in Databases and Information Systems ({ADBIS} 2024)},
  series    = {Lecture Notes in Computer Science},
  volume    = {14918},
  publisher = {Springer Nature Switzerland},
  pages     = {217--230},
  year      = {2024},
  doi       = {10.1007/978-3-031-70626-4_15},
}

@inproceedings{wangMatchCompareSelect2025,
  author    = {Wang, Tianshu and Chen, Xiaoyang and Lin, Hongyu and Chen, Xuanang and Han, Xianpei and Wang, Hao and Zeng, Zhenyu and Sun, Le},
  title     = {{Match, Compare, or Select? An Investigation of Large Language Models for Entity Matching}},
  booktitle = {Proceedings of the 31st International Conference on Computational Linguistics (COLING)},
  publisher = {Association for Computational Linguistics},
  pages     = {96--109},
  year      = {2025},
}
\end{document}